\pdfoutput=1
\documentclass[preprint,12pt]{elsarticle}

\usepackage{amsmath,amssymb}
\usepackage{graphicx}
\usepackage{booktabs}
\usepackage{xcolor}
\usepackage[hidelinks]{hyperref}
\usepackage{lineno}

\graphicspath{{figures/}}

\newcommand{\pp}{\,pp}
\providecommand{\doi}[1]{doi:#1}

\journal{Computer Vision and Image Understanding}

\begin{document}

\begin{frontmatter}

\title{From Pre-Attentive Pop-Out to Diagnostic Meaning: How CNNs and Vision Transformers Use Color from Early to Deep Layers}

\author[ncl]{Hassan Al-Saffar}
\author[ncl]{Alaa Alahmadi\corref{cor1}}
\cortext[cor1]{Corresponding author.}
\ead{Alaa.Alahmadi@newcastle.ac.uk}
\address[ncl]{School of Computing, Newcastle University, Newcastle upon Tyne, United Kingdom}

\begin{abstract}
Deep vision models are widely used where color carries critical information, yet it is unclear where in a network color remains usable, and whether this resembles human vision. We address this with a psychophysical criterion. In human vision, color is registered pre-attentively, so that a color singleton ``pops out'' however many distractors surround it, and it is later integrated with form and context to carry meaning. We train linear probes on frozen activations from every stage of ResNet-18 and every block of ViT-B/16 to detect a red target in synthetic search displays with 4 to 32 distractors, and summarize each layer by its set-size slope: the change in accuracy per doubling of set size. We apply the same probes to pseudo-colored ECG heartbeats, where color signals drug-induced QT-prolongation risk, with grayscale renderings as a control. Early layers of both networks meet the pop-out criterion, decoding the target at ceiling regardless of set size. Deep ResNet-18 stages lose this property ($-10.6$ percentage points per doubling at the final stage), whereas ViT-B/16 retains it at every block (absolute slope ${<}\,0.1$ points). Re-coding the input in opponent-color space reduces the ResNet-18 cost to $-0.4$ points per doubling for homogeneous distractors and $-3.9$ points for heterogeneous ones. On the ECGs, color improves balanced accuracy over grayscale at every depth, and in ViT-B/16 diagnostic performance rises with depth ($0.864$ to $0.945$). The results provide practical guidance on layer and input-encoding choices for color-critical applications, and a simple, human-grounded test for representations in vision models.
\end{abstract}

\begin{keyword}
color pop-out \sep pre-attentive processing \sep visual search \sep linear probing \sep convolutional neural networks \sep vision transformers \sep opponent color \sep representation analysis \sep ECG
\end{keyword}

\end{frontmatter}

\section{Introduction}
\label{sec:intro}

Convolutional neural networks (CNNs) such as ResNet~\cite{he2016} and, more recently, Vision Transformers (ViTs)~\cite{dosovitskiy2021} achieve high accuracy on natural-image recognition, but accuracy alone does not reveal how these models represent elementary visual features internally. This matters in practice: in applications such as medical imaging and remote sensing, color often carries task-critical information, and practitioners routinely extract features from intermediate layers of pretrained backbones. Color is therefore a natural test case. It is among the first attributes the human visual system extracts, it is encoded by opponent mechanisms from the retina onward~\cite{livingstone1988}, and it is the textbook example of a feature that guides attention pre-attentively~\cite{treisman1980,wolfe1994}.

Psychophysics offers an operational definition of ``pre-attentive''. In a visual-search task, an observer reports whether a target is present among $N$ distractors. When the target differs from the distractors by a single basic feature, such as a red item among green ones, search time is nearly independent of $N$, and the target is said to \emph{pop out}~\cite{treisman1980}. When search requires attention to be deployed item by item, performance degrades with $N$. The \emph{set-size slope}, i.e., how performance changes as distractors are added, is therefore the standard diagnostic of pop-out~\cite{wolfe1994,duncan1989}.

This paper applies the same criterion to network representations. Instead of asking only whether color is \emph{present} at a given layer, we ask whether a color singleton remains decodable \emph{independently of the number of distractors}. In the human visual system, color is registered pre-attentively at early stages of the cortical hierarchy~\cite{livingstone1988,treisman1980}. It is then integrated with form and context at later stages, where it can carry meaning, for example that a red region signals danger or disease. If network depth is taken as a loose analogue of that hierarchy, two predictions follow. Early layers should show pop-out, and deeper layers should still use color, but for meaning-level judgments rather than simple detection. Depth alone does not make a representation pre-attentive; it is the set-size test that licenses the comparison. This framing turns a loosely defined question (``do networks process color pre-attentively?'') into a measurable one, with a quantity that has a direct counterpart in human data. To test the second prediction, we need a task in which color carries meaning. Pseudo-colored ECG heartbeat images provide one: a color gradient beneath the waveform flags drug-induced QT prolongation and the associated risk of Torsades de Pointes (TdP)~\cite{alahmadi2021}. Interpreting the color correctly requires relating it to the waveform, and a grayscale rendering of the same task isolates what color contributes. The question also has practical stakes: in such applications, a representation in which a small colored region is diluted by its surroundings is a liability.

We address three questions:
\begin{enumerate}
\item[\textbf{Q1}] \emph{Pre-attentive stage.} Do the early layers of a pretrained CNN (ResNet-18) and a pretrained ViT (ViT-B/16) represent a color singleton in a set-size-independent, pop-out-like way, as human early vision does, and how far into the network does this property extend?
\item[\textbf{Q2}] \emph{Input encoding.} Does a biologically motivated opponent-color input change where, and for which distractor configurations, the pop-out property breaks down?
\item[\textbf{Q3}] \emph{Meaning-level stage.} When color carries diagnostic meaning, as in pseudo-colored ECGs, is it still used by deep layers, and does diagnostic performance increase with depth, as later stages of human processing would suggest?
\end{enumerate}

Our contributions are:
(i)~a layer-wise linear-probing protocol on procedurally generated search displays that quantifies representational pop-out by the psychophysical set-size slope;
(ii)~evidence that early layers of both networks meet the pop-out criterion, that ViT-B/16 keeps meeting it at every block, and that ResNet-18 loses it in its final stage;
(iii)~a controlled comparison of RGB and opponent-color inputs showing that opponent coding removes most of the CNN's deep-layer set-size cost for homogeneous distractors and less of it for heterogeneous distractors, a pattern that parallels distractor-heterogeneity effects in human search~\cite{duncan1989}; and
(iv)~an application of the same protocol to pseudo-colored ECG heartbeats, with grayscale controls, showing that color is used at every depth in both networks. In ViT-B/16, diagnostic performance with color rises with depth, a human-like progression from pre-attentive detection to meaning-level use; in ResNet-18, the contribution of color is concentrated in early stages.

\section{Related work}
\label{sec:related}

\paragraph{Pre-attentive processing and visual search}
Feature Integration Theory distinguishes parallel registration of basic features from serial, attention-demanding binding~\cite{treisman1980}, building on physiological evidence for specialized, partly segregated processing of orientation, color, form and motion~\cite{hubel1962,livingstone1988}. Guided Search reframed pop-out as the guidance of attention by a feature-based priority signal~\cite{wolfe1994}. Duncan and Humphreys~\cite{duncan1989} showed that search efficiency varies continuously with target--distractor and distractor--distractor similarity, so that heterogeneous distractors make search less efficient even when the target differs from each distractor. Itti, Koch and Niebur~\cite{itti1998} implemented bottom-up saliency with red--green and blue--yellow opponent channels. We borrow the set-size manipulation and the homogeneous/heterogeneous distractor contrast from this literature.

\paragraph{Color in deep networks}
Several studies have characterized color selectivity in trained CNNs. Rafegas and Vanrell~\cite{rafegas2018} used physiology-style selectivity indices and found color-selective units at all depths of an object-recognition CNN, with opponent-like early representations and increasing color--shape entanglement in deeper layers. Flachot and Gegenfurtner~\cite{flachot2018} reported that color-responsive first-layer units in AlexNet are tuned to two decorrelated chromatic directions, analogous to the cardinal directions of primate early vision. These works ask \emph{which units are color-tuned}. We ask a complementary, task-defined question: whether a localized color \emph{contrast} remains linearly readable from the whole layer as clutter increases, and whether CNNs and ViTs differ in this respect.

\paragraph{Probing intermediate representations}
Visualization showed that CNN layers progress from edges and color blobs to object parts~\cite{zeiler2014}, and transfer experiments quantified the shift from general to task-specific features~\cite{yosinski2014}. Linear probes, i.e., linear classifiers trained on frozen activations, measure how accessible a given property is at each depth~\cite{alain2017} and have been widely used in vision and language~\cite{hewitt2019}. We use linear probes on a property defined by a classic psychophysical paradigm.

\paragraph{CNNs versus ViTs}
CNNs impose local receptive fields and progressive spatial down-sampling~\cite{lecun1989,simonyan2015,he2016}, whereas ViT patch tokens interact globally from the first block and keep a constant spatial resolution~\cite{dosovitskiy2021}. ViT representations are more uniform across depth than those of CNNs~\cite{raghu2021} and are more robust to occlusion and perturbation~\cite{naseer2021}. ImageNet-trained CNNs also rely more on texture than on global shape~\cite{geirhos2019,baker2018}. These differences lead to opposite predictions for a small, localized color contrast: down-sampling should dilute it in a CNN, whereas global token mixing should preserve it in a ViT.

\section{Methods}
\label{sec:methods}

\subsection{Models and feature readout}
\label{sec:models}
We compare two ImageNet-1K~\cite{deng2009} pretrained networks with frozen weights: ResNet-18~\cite{he2016} and ViT-B/16~\cite{dosovitskiy2021} (12 encoder blocks).
Activations are captured with forward hooks. For ResNet-18 we read out the stem (after max-pooling) and the output of each of the four residual stages, whose spatial resolution falls from $56{\times}56$ to $7{\times}7$ while channel count rises from 64 to 512. Each $[C,H,W]$ tensor is reduced to a $C$-dimensional vector by global average pooling (GAP), the same pooling ResNet-18 applies before its classifier. For ViT-B/16 we read out the class (CLS) token, a 768-dimensional vector, after each of the 12 blocks; this is the token the model itself uses for classification. Each architecture is therefore read out through its native aggregation mechanism, a choice we revisit in Section~\ref{sec:limitations}.

\subsection{Linear probes}
\label{sec:probes}
At each layer, a probe consisting of feature standardization followed by L2-regularized logistic regression (scikit-learn~\cite{pedregosa2011}; $C=1.0$, L-BFGS, 1000 iterations) is trained to predict a binary label. The scaler is fit on training data only. Because the probe is linear and the network is frozen, probe accuracy measures how readily the property can be read from the existing representation, not what could be learned by fine-tuning~\cite{alain2017}. A drop in accuracy therefore indicates that the property is less \emph{linearly accessible}, not necessarily that it is absent.

\subsection{Synthetic search displays}
\label{sec:stimuli}
\begin{figure}[!htbp]
\centering
\includegraphics[width=0.82\textwidth,height=0.72\textheight,keepaspectratio]{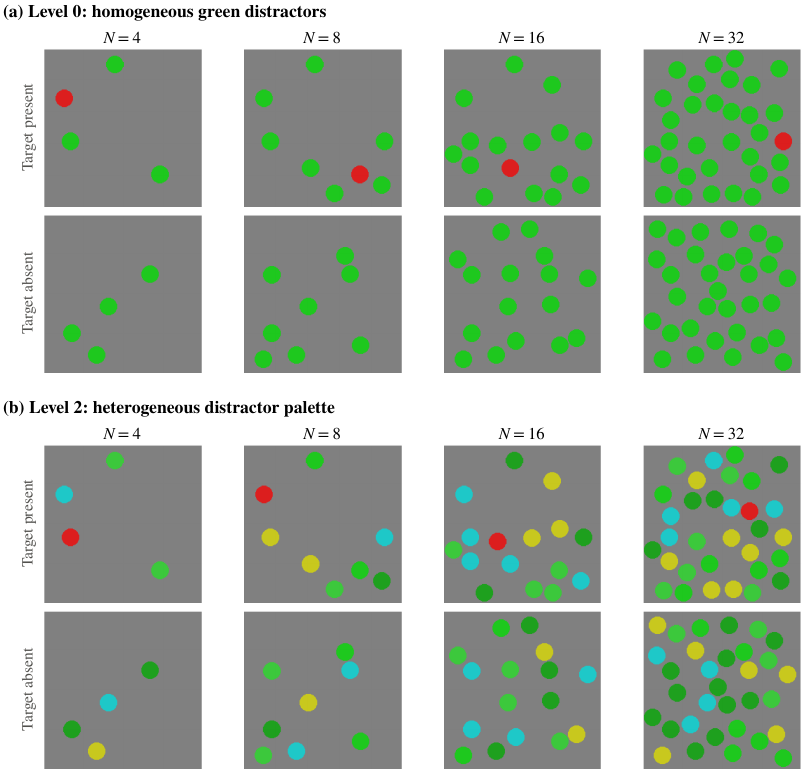}
\caption{Example search displays. Each display contains $N$ distractor disks with (top row of each panel) or without (bottom row) a single red target. (a)~Level~0: homogeneous green distractors. (b)~Level~2: heterogeneous distractors drawn from three greens, a yellow and a cyan.}
\label{fig:stimuli}
\end{figure}

Following the minimal-stimulus logic of visual-search experiments~\cite{treisman1980}, we generate $224{\times}224$ images of non-overlapping disks (radius 12\,px, minimum gap 2\,px) on a uniform gray background (RGB 128,128,128). Target-present images contain one red disk (RGB 220,30,30) among $N$ distractors; target-absent images contain distractors only. Two distractor conditions are used. In \emph{Level~0} (homogeneous), all distractors are green (RGB 30,200,30). In \emph{Level~2} (heterogeneous), distractors are drawn from a five-color palette of three greens, a yellow and a cyan (Fig.~\ref{fig:stimuli}). Set size takes the values $N\in\{4,8,16,32\}$. For each condition and random seed (five seeds), we generate 2,000 training and 1,000 test images, class-balanced and deterministically seeded.
Images are generated on the fly.

\subsection{Set-size slope}
\label{sec:slope}
To summarize the set-size dependence of a layer with a single number, we fit, for each seed, a line relating probe accuracy to $\log_2 N$ and report the slope in percentage points (pp) per doubling of $N$, as mean $\pm$ s.d.\ over seeds. A slope near zero indicates that the singleton is equally decodable regardless of clutter, the representational analogue of pop-out. A clearly negative slope indicates that decodability degrades as distractors are added, the analogue of inefficient search. We use a logarithmic axis because set sizes were sampled geometrically.

\subsection{Opponent-color input encoding}
\label{sec:opponent}
To test whether the input color space changes the depth profile, all synthetic experiments are repeated with an opponent transform in place of RGB. For $R,G,B\in[0,1]$:
\begin{equation}
I=\frac{R+G+B}{3},\qquad RG=R-G,\qquad BY=B-\frac{R+G}{2}.
\label{eq:opp}
\end{equation}
Channels are standardized with means $(0.50, 0.00, 0.00)$ and standard deviations $(0.20, 0.30, 0.30)$ and fed to the unchanged network in place of the R, G and B planes. Only the input tensor changes. Hooks, pooling and probes are identical to the RGB condition, and neither network was trained on opponent inputs.

\subsection{Pseudo-colored ECG heartbeats}
\label{sec:ecg}
\begin{figure}[!htbp]
\centering
\includegraphics[width=0.7\textwidth,height=0.72\textheight,keepaspectratio]{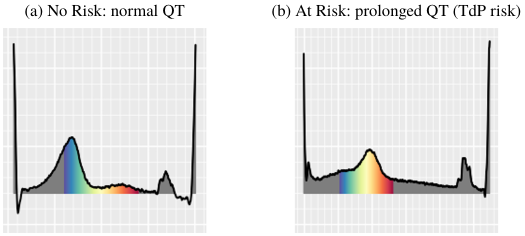}
\caption{Example pseudo-colored ECG heartbeats~\cite{alahmadi2021}. The spectral gradient beneath the waveform encodes ventricular repolarization. (a)~A No Risk beat with a normal QT interval. (b)~An At Risk beat with a prolonged QT interval associated with TdP risk.}
\label{fig:ecg}
\end{figure}

We apply the same pipeline to 5,035 pseudo-colored single-heartbeat ECG images (181 At Risk, 4,854 No Risk) from Alahmadi et al.~\cite{alahmadi2021}. In these images, a spectral color gradient beneath the waveform encodes the duration of ventricular repolarization, so that QT prolongation associated with TdP risk is visible in the coloring of the T-wave region (Fig.~\ref{fig:ecg}).
Images are resized to $224{\times}224$ with standard ImageNet normalization. A separately rendered grayscale version of the dataset (181 At Risk, 4,573 No Risk), which shows the same waveforms without the color gradient, isolates the contribution of color.
Because the classes are highly imbalanced (3.6\% At Risk), probes use balanced class weights. We report balanced accuracy (primary metric), sensitivity (At Risk recall), specificity (No Risk recall), At Risk F1 and macro F1, as mean $\pm$ s.d.\ over five stratified cross-validation folds.

\section{Results}
\label{sec:results}

\subsection{Pop-out is preserved through ViT-B/16 but lost in late ResNet-18 stages}
\label{sec:res-arch}

\begin{figure}[!htbp]
\centering
\includegraphics[width=\textwidth,height=0.72\textheight,keepaspectratio]{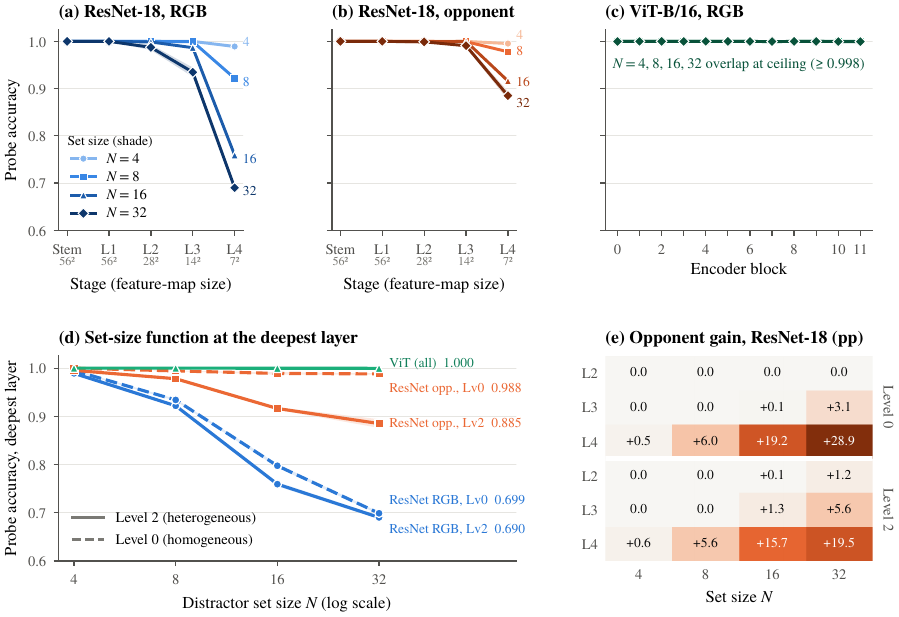}
\caption{Color pop-out across depth on synthetic search displays (mean $\pm$ 1 s.d.\ over five seeds; bands are often narrower than the markers). (a)~ResNet-18 with RGB input, Level~2. Shades of blue denote set size; the numbers under the stage labels give the feature-map resolution. (b)~The same with opponent-color input. (c)~ViT-B/16 with RGB input; the four set sizes overlap at ceiling. (d)~Set-size function at the deepest probed layer (ResNet-18 Stage~4, ViT-B/16 Block~11): pop-out corresponds to a flat line. Solid lines, heterogeneous distractors (Level~2); dashed lines, homogeneous distractors (Level~0). ViT-B/16 is at ceiling for both encodings and both levels. (e)~Gain from opponent encoding for ResNet-18 (opponent minus RGB accuracy, in percentage points) at Stages~2--4. Stem and Stage~1 are at ceiling under both encodings and are omitted.}
\label{fig:synthetic}
\end{figure}

Figure~\ref{fig:synthetic}a,c shows probe accuracy as a function of depth for the heterogeneous (Level~2) displays. In ResNet-18, the target is perfectly decodable at the stem and Stage~1 for every set size. Decodability then declines with depth, more steeply for larger displays. At $N=32$, accuracy falls from 1.000 at Stage~1 to $0.987\pm0.006$ at Stage~2, $0.935\pm0.010$ at Stage~3 and $0.690\pm0.003$ at Stage~4. The four set-size curves start together and fan out without crossing, so depth and clutter interact. In ViT-B/16, the curves for all set sizes overlap at ceiling throughout: accuracy is at least 0.998 at every block and every $N$.

\subsection{The deepest CNN stage shows a set-size effect}
\label{sec:res-slope}
Figure~\ref{fig:synthetic}d plots the deepest-layer accuracy against set size, the format of a behavioral search function, and Table~\ref{tab:deepest} gives the corresponding values and slopes. For ResNet-18 with RGB input, Stage~4 accuracy drops by $10.6\pm0.1$\pp{} per doubling of $N$ with heterogeneous distractors and by $10.3\pm0.2$\pp{} with homogeneous ones. The two RGB functions are almost identical (0.690 vs.\ 0.699 at $N=32$), so in RGB the deep-layer cost is driven by the number of distractors rather than by their chromatic variety. Earlier stages are close to set-size independent: the slope is 0.00\pp{} at the stem and Stage~1 in all conditions and at most $-2.1$\pp{} at Stage~3 (Appendix Table~\ref{tab:appendix}). By contrast, the absolute ViT-B/16 slope does not exceed 0.08\pp{} per doubling at any block, for either encoding or distractor level. By the psychophysical criterion, ViT-B/16 meets the pop-out criterion at every depth, whereas ResNet-18 meets it early but not at its final stage.

\begin{table}[!htbp]
\centering
\caption{Probe accuracy at the deepest probed layer (ResNet-18 Stage~4; ViT-B/16 Block~11) as a function of set size $N$, with the set-size slope in percentage points per doubling of $N$. Mean $\pm$ s.d.\ over five seeds. ViT-B/16 values for Level~0 and for opponent input are also at ceiling (not shown).}
\label{tab:deepest}
\footnotesize
\setlength{\tabcolsep}{4pt}
\begin{tabular}{lccccc}
\toprule
 & \multicolumn{4}{c}{ResNet-18, Stage 4} & ViT-B/16, Block 11 \\
\cmidrule(lr){2-5}\cmidrule(lr){6-6}
 & \multicolumn{2}{c}{Level 0 (homogeneous)} & \multicolumn{2}{c}{Level 2 (heterogeneous)} & Level 2 \\
\cmidrule(lr){2-3}\cmidrule(lr){4-5}\cmidrule(lr){6-6}
$N$ & RGB & Opponent & RGB & Opponent & RGB \\
\midrule
4 & $0.995 \pm 0.002$ & $1.000 \pm 0.000$ & $0.989 \pm 0.004$ & $0.995 \pm 0.002$ & $1.000 \pm 0.000$ \\
8 & $0.934 \pm 0.002$ & $0.994 \pm 0.000$ & $0.922 \pm 0.002$ & $0.978 \pm 0.002$ & $1.000 \pm 0.000$ \\
16 & $0.797 \pm 0.004$ & $0.989 \pm 0.003$ & $0.759 \pm 0.004$ & $0.916 \pm 0.003$ & $1.000 \pm 0.000$ \\
32 & $0.699 \pm 0.002$ & $0.988 \pm 0.001$ & $0.690 \pm 0.003$ & $0.885 \pm 0.009$ & $1.000 \pm 0.001$ \\
\midrule Slope (pp/doubling) & $-10.25 \pm 0.16$ & $-0.41 \pm 0.02$ & $-10.60 \pm 0.06$ & $-3.93 \pm 0.21$ & $-0.01 \pm 0.02$ \\
\bottomrule
\end{tabular}
\end{table}

\subsection{Opponent-color input restores late-stage pop-out, but less so with heterogeneous distractors}
\label{sec:res-opp}
With opponent input (Fig.~\ref{fig:synthetic}b), ResNet-18 remains at or near ceiling (${\geq}\,0.999$) through Stage~2 and loses far less decodability at Stages~3--4. The gain is concentrated where RGB had degraded: it is zero at the stem and Stage~1, at most $+1.2$\pp{} at Stage~2, and grows with set size at Stage~4 (Fig.~\ref{fig:synthetic}e). With homogeneous distractors, opponent coding nearly removes the set-size effect: Stage~4 accuracy at $N=32$ rises from $0.699$ to $0.988$ ($+28.9$\pp), and the slope falls from $-10.3$ to $-0.4$\pp{} per doubling. With heterogeneous distractors, the recovery is substantial but incomplete: accuracy rises from $0.690$ to $0.885$ ($+19.5$\pp), and a slope of $-3.9$\pp{} per doubling remains (Table~\ref{tab:deepest}). Distractor heterogeneity therefore has almost no effect under RGB input but a clear effect under opponent input. ViT-B/16 is at ceiling under both encodings, so there is no room for an effect.

\subsection{Diagnostic color in ECG heartbeats}
\label{sec:res-ecg}
\begin{figure}[!htbp]
\centering
\includegraphics[width=\textwidth,height=0.72\textheight,keepaspectratio]{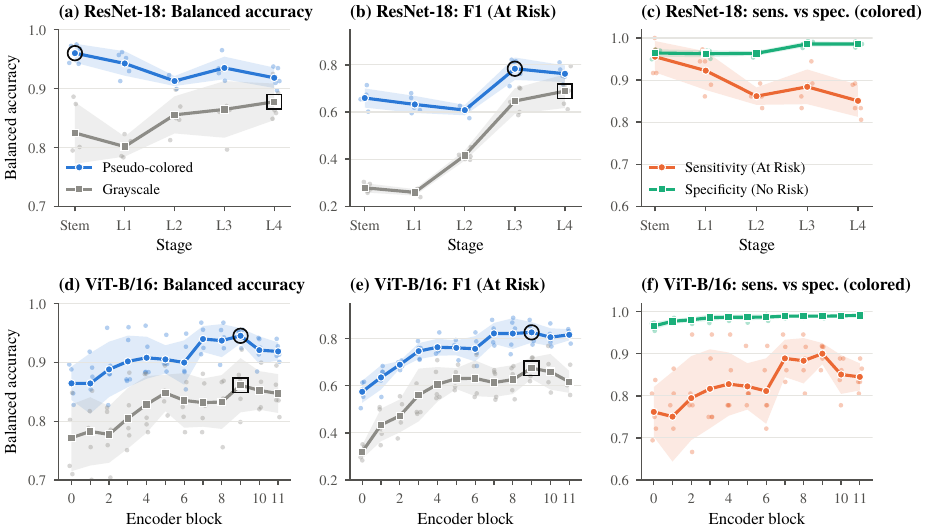}
\caption{Layer-wise probing of pseudo-colored (blue) and grayscale (gray) ECG heartbeats, five-fold stratified cross-validation. Lines show means, bands $\pm$1 s.d., and small dots individual folds. Open markers indicate the best layer for each condition. Top row, ResNet-18; bottom row, ViT-B/16. (a,d)~Balanced accuracy. (b,e)~At Risk F1. (c,f)~Sensitivity and specificity for colored images, which show the operating-point shift with depth in ResNet-18 and the joint improvement in ViT-B/16.}
\label{fig:hb}
\end{figure}

Figure~\ref{fig:hb} and Table~\ref{tab:hb} summarize the ECG experiment. Color is informative at every depth in both architectures. For ResNet-18, the colored images give higher balanced accuracy than the grayscale images at every stage, and the best-layer gap is 8.3\pp{} ($0.960$ vs.\ $0.877$). For ViT-B/16, the colored images are better at every block, with a best-layer gap of 8.4\pp{} ($0.945$ vs.\ $0.861$, both at Block~9).

Color is also used by the deepest layers. The advantage of colored over grayscale images at the final layer is 4.1\pp{} for ResNet-18 (Stage~4) and 7.1\pp{} for ViT-B/16 (Block~11). Across layers, it ranges from 4.1 to 14.1\pp{} in ResNet-18, largest at the stem and Stage~1, and from 5.7 to 11.0\pp{} in ViT-B/16, with no systematic decline with depth.

The two architectures distribute this information differently across depth. In ViT-B/16, all metrics on colored images improve with depth. Balanced accuracy rises from $0.864\pm0.028$ at Block~0 to $0.945\pm0.013$ at Block~9, sensitivity from $0.762$ to $0.900$, and At Risk F1 from $0.575$ to $0.827$; sensitivity and specificity rise together (Fig.~\ref{fig:hb}f). In ResNet-18, balanced accuracy is highest at the stem ($0.960\pm0.016$), reaches its minimum at Stage~2 ($0.913\pm0.008$), and partially recovers at Stage~3 ($0.935\pm0.019$). At Risk F1 and macro F1, however, peak at Stage~3 ($0.784\pm0.048$ and $0.887\pm0.025$). The disagreement arises from an operating-point shift (Fig.~\ref{fig:hb}c). From the stem to Stage~4, sensitivity falls from $0.956$ to $0.851$ while specificity rises from $0.964$ to $0.986$. Balanced accuracy weights the two classes equally and therefore favors the stem. F1 depends on precision, which in a dataset with 3.6\% positives is dominated by the false-positive rate, and therefore favors the more specific deeper stages. Without color, the ResNet-18 profile rises with depth (balanced accuracy $0.824$ at the stem to $0.877$ at Stage~4), consistent with waveform-shape information that becomes accessible only deeper in the network.

\begin{table}[!htbp]
\centering
\caption{Best-layer performance on the ECG heartbeat task for colored and grayscale images (best layer selected by balanced accuracy). Mean $\pm$ s.d.\ over five stratified folds.}
\label{tab:hb}
\footnotesize
\setlength{\tabcolsep}{3pt}
\begin{tabular}{lllccccc}
\toprule
Model & Input & Layer & Bal.\ acc. & Sensitivity & Specificity & F1 (At Risk) & Macro F1 \\
\midrule
ResNet-18 & Pseudo-colored & Stem & $0.960 \pm 0.016$ & $0.956 \pm 0.037$ & $0.964 \pm 0.009$ & $0.659 \pm 0.041$ & $0.820 \pm 0.022$ \\
 & Grayscale & Stage 4 & $0.877 \pm 0.031$ & $0.774 \pm 0.059$ & $0.981 \pm 0.006$ & $0.689 \pm 0.072$ & $0.837 \pm 0.038$ \\
\addlinespace
ViT-B/16 & Pseudo-colored & Block 9 & $0.945 \pm 0.013$ & $0.900 \pm 0.025$ & $0.989 \pm 0.004$ & $0.827 \pm 0.044$ & $0.910 \pm 0.023$ \\
 & Grayscale & Block 9 & $0.861 \pm 0.046$ & $0.740 \pm 0.095$ & $0.982 \pm 0.004$ & $0.675 \pm 0.045$ & $0.830 \pm 0.023$ \\
\bottomrule
\end{tabular}
\end{table}

\section{Discussion}
\label{sec:discussion}

\subsection{Why pop-out is lost late in ResNet-18 but not in ViT-B/16}
\label{sec:disc-arch}
The pattern in ResNet-18 follows the structure of its readout. Each stage halves spatial resolution, and our probe, like the network's own classifier, sees the GAP of each channel. A single 12\,px target covers a small fraction of the image. As resolution falls and receptive fields grow, units that respond to the target also integrate increasing amounts of distractor signal, and GAP then sums target and distractor responses into one value per channel. Every additional distractor adds variance to these pooled features while the target's contribution stays fixed, so a fixed linear readout becomes less reliable as $N$ grows. That is exactly a set-size effect. At early stages, color-selective channels are still close to pixel-level, so the red target produces a distinctive response that survives pooling, and the slope stays near zero.

This account has a direct counterpart in the psychophysics of search. Set-size effects in accuracy do not by themselves imply serial, capacity-limited attention: signal-detection models show that they arise whenever each added distractor contributes noise to a parallel decision~\cite{palmer2000}. The deep stages of ResNet-18 are a concrete instance. The network is entirely feedforward and parallel, yet spatial pooling produces a set-size cost of the kind usually attributed to inefficient search. For vision science, this offers a reminder that a set-size slope reflects how target and distractor signals are combined, not only whether attention is deployed serially.

ViT-B/16 avoids this dilution in two ways: tokens keep a constant 14$\times$14 grid at every block, and the CLS token is formed by learned attention rather than uniform averaging, so it can weight the target patch selectively. Our results show that this mechanism suffices to keep a color singleton decodable without any set-size cost at every depth. They do not separate the contributions of the two factors, which we discuss below.

\subsection{Why opponent encoding helps late, and why heterogeneity matters}
\label{sec:disc-opp}
We had expected an opponent input to matter most early, by analogy with its role in biological saliency models~\cite{itti1998}. Instead, its benefit appears only where RGB performance has already degraded, because early layers are at ceiling under either encoding. One plausible mechanism is that the opponent transform concentrates the red--green contrast of the target into a single input plane ($RG=R-G$). Pretrained first-layer filters, which were tuned to correlated RGB planes, then produce a stronger and more separable target response relative to the distractors, and this response survives subsequent pooling. We note that this is a distribution shift as much as a change of color space. The networks were not trained on opponent inputs, so the effect should be read as ``this input re-coding protects the color contrast through depth'' rather than as evidence that opponent processing per se is what CNNs lack.

The interaction with distractor heterogeneity is informative. Under opponent coding, homogeneous green distractors all share one strongly negative $RG$ value, far from the target's strongly positive value, so the target remains separable even after heavy pooling. Heterogeneous distractors include yellow, whose $RG$ value of zero lies closer to the target, and cyan, which differs from the greens along $BY$. Together they spread distractor responses, narrow the margin between target and distractors and leave a residual set-size cost. This is qualitatively the pattern Duncan and Humphreys~\cite{duncan1989} described in human search, where lower distractor--distractor similarity makes search less efficient. Under RGB input the deep-layer cost is already so large that heterogeneity adds little.

\subsection{From pre-attentive detection to meaning-level use of color}
\label{sec:disc-ecg}
In the synthetic task, the label is defined by a pixel-level property, the presence of red, which is most accessible before spatial abstraction. In the ECG task, the label depends on how the extent and placement of the color gradient relate to the waveform: a relational property defined over a larger region. ViT-B/16 makes this information progressively more accessible with depth. In ResNet-18, the information is readable from the stem (where the gradient is directly visible) and again from Stage~3, but depth moves the probe toward high specificity at the expense of sensitivity. For a screening application, where missed At Risk cases are costly, the stem's higher sensitivity may be preferable; where false alarms are costly, Stage~3 is. The choice of layer is therefore a clinical operating-point decision as well as a representational one. The consistent eight-point advantage of colored over grayscale images in both architectures shows that the pseudo-coloring carries information that the networks exploit beyond waveform shape, but see Section~\ref{sec:limitations} for the limits of this comparison.

Taken together, the two experiments map onto the two levels of human color processing. On the synthetic displays, the early layers of both networks behave like a pre-attentive stage: a color singleton is read out perfectly and independently of clutter, as Feature Integration Theory predicts for early vision~\cite{treisman1980}. On the ECG task, color is still used at the deepest layers. In ViT-B/16, diagnostic performance with color rises with depth, the progression one would expect if color is first detected and then integrated with waveform shape into a meaning-level judgment. ResNet-18 shows this progression only partly: its deep stages lose the pop-out property, color adds the most information in its early stages, and only the F1 score, not balanced accuracy, favors a deeper stage. In this sense, ViT-B/16 is the more human-like of the two models: it keeps a pre-attentive-like color signal available at every depth while building more diagnostic representations on top of it.

\subsection{Implications for model and layer selection}
For CNN pipelines that depend on small, localized color cues, such as a colored marker, lesion or annotation in a cluttered scene, features from early to middle stages, or an opponent-type input re-coding, preserve the cue better than the final pooled embedding does. For tasks in which color carries semantic meaning across a region, deeper layers, or a globally attending architecture, are better choices. The set-size slope can be computed for any model and color cue from synthetic displays alone, which makes it a low-cost diagnostic to run before committing to a backbone for a color-critical application. More broadly, the results show that two architectures with similar recognition accuracy can differ sharply on a classic psychophysical criterion, so such criteria are a useful complement to accuracy when comparing vision models.

\subsection{Limitations}
\label{sec:limitations}
\emph{Readout.} Each architecture is probed through its native aggregation: GAP for ResNet-18 and the CLS token for ViT-B/16. Part of the architectural difference may therefore reflect the readout rather than the representation. A spatially resolved readout for ResNet-18 (e.g., max-pooling or a probe on the full feature map) and mean-pooled patch tokens for ViT-B/16 would separate the two. Similarly, a pixel-space probe and randomly initialized networks would establish how much of the early-layer ceiling performance is due to pretraining.
\emph{Linear decodability.} Probe accuracy is a lower bound on the information present. A layer with lower linear accuracy may still encode the target non-linearly.
\emph{Stimuli.} We test a single target hue, two distractor configurations and fixed disk geometry. Other color pairs, target sizes and naturalistic scenes may behave differently. The ViT ceiling also means our design cannot reveal set-size effects that might emerge in ViTs under harder conditions, such as lower target--distractor contrast or smaller targets.
\emph{Opponent input.} The opponent transform is applied to networks pretrained on RGB, so its effect combines a change of color space with a distribution shift.
\emph{ECG data.} The color and the spatial extent of the gradient covary, so chrominance and extent cannot be fully disentangled. The grayscale images form a separately rendered set with 281 fewer No Risk examples, so the color--grayscale comparison is not perfectly paired. The minority class (181 images) makes sensitivity and F1 noisier than specificity.
\emph{Models.} Results are for one ImageNet-1K-pretrained CNN and one ViT. Deeper CNNs, hierarchical transformers and self-supervised models may distribute color information differently.

\section{Conclusion}
\label{sec:conclusion}
Human color vision registers color pre-attentively at early stages and later integrates it with form and context to carry meaning. We tested whether pretrained vision models show a similar division across depth, using synthetic search displays for the first level and pseudo-colored ECGs for the second. In both ResNet-18 and ViT-B/16, early layers meet the psychophysical criterion for pop-out: a color singleton is decodable independently of the number of distractors. ViT-B/16 keeps this property at every block. ResNet-18 loses it in its final stage, where linear decodability falls by about ten percentage points each time the number of distractors doubles. An opponent-color input largely removes this cost for homogeneous distractors and partly for heterogeneous ones, mirroring the effect of distractor heterogeneity on human search. When color carries diagnostic meaning, both networks still use it at every depth, adding 4--14 points of balanced accuracy over grayscale. In ViT-B/16, diagnostic performance rises with depth, a human-like progression from pre-attentive detection to meaning-level use; in ResNet-18, the benefit of color is concentrated early. Future work will separate representation from readout, extend the analysis to more architectures and training objectives, and validate the medical findings on larger, more balanced clinical data.

\appendix
\section{Per-stage results for ResNet-18}
\label{app:a}

\begin{table}[!htbp]
\centering
\caption{ResNet-18 probe accuracy at $N=32$ and set-size slope (pp per doubling of $N$) at every stage, for both distractor levels and both input encodings. Mean $\pm$ s.d.\ over five seeds.}
\label{tab:appendix}
\small
\setlength{\tabcolsep}{3pt}
\begin{tabular}{lcccccccc}
\toprule
 & \multicolumn{4}{c}{Level 0 (homogeneous)} & \multicolumn{4}{c}{Level 2 (heterogeneous)} \\
\cmidrule(lr){2-5}\cmidrule(lr){6-9}
 & \multicolumn{2}{c}{RGB} & \multicolumn{2}{c}{Opponent} & \multicolumn{2}{c}{RGB} & \multicolumn{2}{c}{Opponent} \\
\cmidrule(lr){2-3}\cmidrule(lr){4-5}\cmidrule(lr){6-7}\cmidrule(lr){8-9}
Stage & Acc. & Slope & Acc. & Slope & Acc. & Slope & Acc. & Slope \\
\midrule
Stem & $1.000 \pm 0.000$ & $0.00$ & $1.000 \pm 0.000$ & $0.00$ & $1.000 \pm 0.000$ & $0.00$ & $1.000 \pm 0.000$ & $0.00$ \\
Stage 1 & $1.000 \pm 0.000$ & $0.00$ & $1.000 \pm 0.000$ & $0.00$ & $1.000 \pm 0.000$ & $0.00$ & $1.000 \pm 0.000$ & $0.00$ \\
Stage 2 & $1.000 \pm 0.001$ & $-0.01$ & $1.000 \pm 0.000$ & $0.00$ & $0.987 \pm 0.006$ & $-0.39$ & $0.999 \pm 0.000$ & $-0.04$ \\
Stage 3 & $0.969 \pm 0.004$ & $-0.95$ & $1.000 \pm 0.000$ & $0.00$ & $0.935 \pm 0.010$ & $-2.08$ & $0.991 \pm 0.003$ & $-0.27$ \\
Stage 4 & $0.699 \pm 0.002$ & $-10.25$ & $0.988 \pm 0.001$ & $-0.41$ & $0.690 \pm 0.003$ & $-10.60$ & $0.885 \pm 0.009$ & $-3.93$ \\
\bottomrule
\end{tabular}
\end{table}

Per-fold ECG results, per-seed synthetic results and the scripts that generate every figure and table in this paper are available from the corresponding author on request.

\section*{Data availability}
The per-seed synthetic results, the per-fold ECG results and the analysis scripts that generate every figure and table in this paper will be made available on request. The stimulus parameters, layer readout and probe settings are fully specified in Section~\ref{sec:methods}. The ECG heartbeat dataset was provided under~\cite{alahmadi2021} and is not redistributed.

\section*{CRediT authorship contribution statement}
\textbf{Hassan Al-Saffar:} Investigation, Formal analysis, Writing -- original draft, Visualization.
\textbf{Alaa Alahmadi:} Conceptualization, Investigation, Resources, Writing -- review \& editing, Supervision.

\section*{Funding}
This research did not receive any specific grant from funding agencies in the public, commercial, or not-for-profit sectors.

\section*{Declaration of competing interest}
The authors declare that they have no known competing financial interests or personal relationships that could have appeared to influence the work reported in this paper.

\end{document}